\documentclass[conference]{IEEEtran}
\IEEEoverridecommandlockouts
\usepackage{cite}
\usepackage{amsmath,amssymb,amsfonts}
\usepackage{algorithmic}
\usepackage{graphicx}
\usepackage{textcomp}
\usepackage{glossaries}
\usepackage{xcolor}
\usepackage{multirow}
\usepackage{pifont}
\usepackage{cuted}
\usepackage[caption=false,font=footnotesize]{subfig}
\usepackage{tabularx}
\usepackage{booktabs}
\usepackage{float}
\usepackage{xcolor}
\def\BibTeX{{\rm B\kern-.05em{\sc i\kern-.025em b}\kern-.08em
    T\kern-.1667em\lower.7ex\hbox{E}\kern-.125emX}}

\begin{document}

\title{ DG-BevGAN: Domain-Generalized BEV Image Synthesis via Multi-Task Adversarial Learning \\
}


\author{
    \IEEEauthorblockN{
        Rania Benaissa\textsuperscript{1,2}, 
        Antonyo Musabini\textsuperscript{1}, 
        Rachid Benmokhtar\textsuperscript{1}, 
        Philippe Xu\textsuperscript{2}, and 
        Xavier Perrotton\textsuperscript{1}
    }
    \IEEEauthorblockA{
        \textsuperscript{1}Brain Division $|$ \textit{Valeo} anSWer AI R\&D center, Créteil, France \\
        Email: \{rania.benaissa, antonyo.musabini, rachid.benmokhtar, xavier.perrotton\}@valeo.com
    }
    \IEEEauthorblockA{
        \textsuperscript{2}U2IS, ENSTA, Institut Polytechnique de Paris, Palaiseau, France \\
        Email: philippe.xu@ensta.fr
    }
}

\maketitle

\raggedbottom

\newacronym{bev}{BEV}{Bird Eye View}
\newacronym{ipm}{IPM}{Inverse Perspective Mapping}
\newacronym{gan}{GAN}{Generative Adversarial Networks}
\newacronym{cgan}{cGANs}{Conditional Generative Adversarial Networks}
\newacronym{pd}{PD}{Parallel Domain}
\newacronym{psnr}{PSNR}{Peak Signal-to-Noise Ratio}
\newacronym{msssim}{MS-SSIM}{Multi-Scale Structural SIMilarity}
\newacronym{sd}{SD}{Sharpness Difference}
\newacronym{lpips}{LPIPS}{Learned Perceptual Image Patch Similarity}
\newacronym{fid}{FID}{Frechet Inception Distance}
\newacronym{lsgan}{LSGAN}{Least Squares GAN}
\newacronym{mlp}{MLP}{Multi-Layer Perceptron}
\newacronym{adas}{ADAS}{Advanced Driver Assistance Systems}
\newacronym{slam}{SLAM}{Simultaneous Localization and Mapping}
\newacronym{dgbevgan}{DG-BevGAN}{Domain-Generalized-BevGAN }
\newacronym{dtbevgan}{DT-BevGAN}{Domain-Transfer-BevGAN }

\begin{abstract}
\acrfull{bev} representations are widely used in autonomous driving for perception and driver assistance. While homography-based surround-view systems improve driving context awareness, they are limited by range and occlusions and suffer from geometric distortions. Learning-based \acrshort{bev} representations address these issues for perception tasks but typically do not generate a coherent visualization for the driver.

In this work, we introduce a multi-task adversarial training framework for \acrshort{bev} image synthesis to bridge the gap between synthetic and real data. We propose two strategies: (1) \acrfull{dgbevgan}, which improves learned representations by incorporating an auxiliary task, and (2) \acrfull{dtbevgan}, a two-phase training scheme that first learns features from real data on auxiliary tasks from which the generative head is then trained to synthesize \acrshort{bev} images on synthetic data.


 Both approaches demonstrate the feasibility of GAN-based \acrshort{bev} image generation for real vehicles equipped with fisheye cameras, including unseen configurations. In particular, DT-BevGAN improves geometric layout consistency in certain real-world scenarios, while DG-BevGAN achieves the best overall perceptual and quantitative results on synthetic benchmarks, outperforming the baseline on four out of five metrics (improvement of $21\%$ on LPIPS and on $15\%$ on FID).


\end{abstract}

\begin{IEEEkeywords}
Generative Models, Image Generation, Domain Shift, Driving Assistance Systems, Autonomous Vehicles.
\end{IEEEkeywords}

\section{Introduction}

\acrfull{bev} perception has emerged as a central research direction for autonomous driving, as it seeks to fuse features from multiple camera views into a unified spatial representation. Such representations provide rich semantic information, precise object localization, and absolute scales, which are essential to design reliable and safer perception systems. Recent advances in \acrshort{bev} perception \cite{projection_survey} mainly focus on predictive tasks in which multi-view images are projected onto BEV grids to estimate semantic representations of the scene, including objects detection, semantics or occupancy maps, thereby emphasizing scene understanding over visual realism. Despite challenges arising for these tasks and sensors configuration (like occlusions or camera-related distortions), multiple datasets are publicly available to facilitate benchmarking and evaluation.

\begin{figure}[!t]
\centering
\belowcaptionskip1ex

\subfloat[Fisheye images.\label{fig:fisheye_intro}]{
    \includegraphics[width=0.515\linewidth]{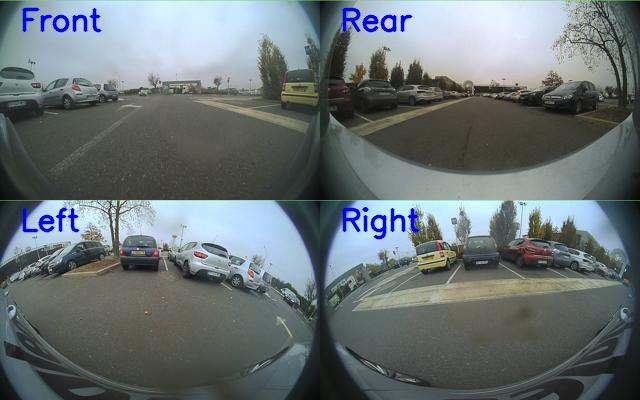}
}
\subfloat[Homography\label{fig:res_bevgan_dagger_intro}]{
    \includegraphics[width=0.32\linewidth]{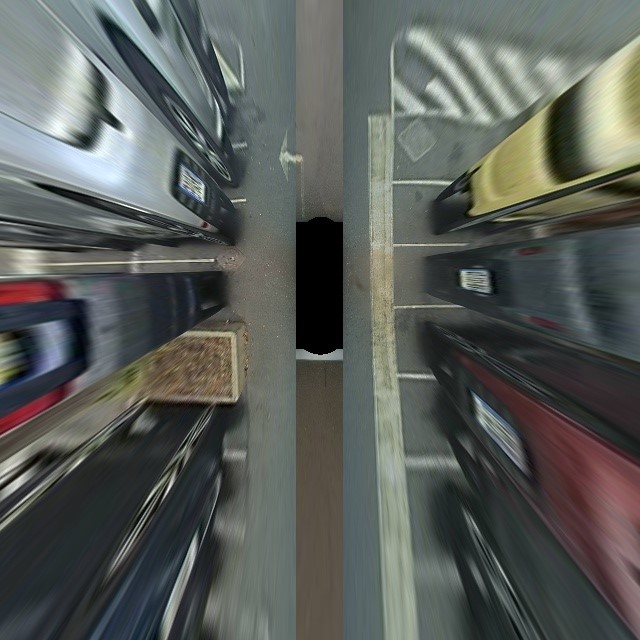}
}

\subfloat[DT-BevGAN.\label{fig:res_dtbevgan_intro}]{
    \includegraphics[width=0.32\linewidth]{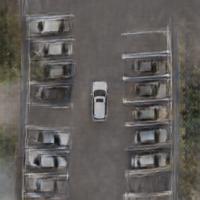}
}
\hfill
\subfloat[DG-BevGAN.\label{fig:res_dgbevgan_intro}]{
    \includegraphics[width=0.62\linewidth]{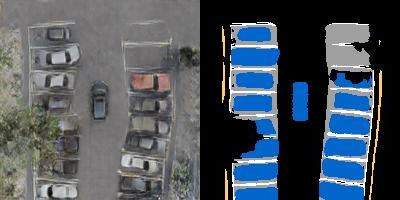}
}
\caption{BEV Images synthesized from real-world fisheye images using DT-BevGAN and DG-BevGAN.}
\label{fig:intro_belleEpine}
\end{figure}

In contrast, synthesizing photorealistic \acrshort{bev} images from a set of surround-view inputs (like in Fig. \ref{fig:fisheye_intro}) remains underexplored as it is particularly challenging to maintain coherent geometry between different views while recovering fine-grained details, consistent textures and lighting throughout the scene. Moreover, the absence of real-world datasets containing paired \acrshort{bev} images limits the practical application of these models in real vehicles, since collecting such data would require expensive equipment and a carefully calibrated multi-sensor setup.

Despite these challenges, generating high-fidelity \acrshort{bev} images is of particular importance for HMI systems as it provides end-users with one single intuitive and interpretable view of the environment surrounding their vehicles, which improves their contextual awareness and fosters their trust. These images can also be used as alternative inputs for downstream perception tasks, ensuring geometric consistency between inputs and outputs.

Several works address the problem of \acrshort{bev} image synthesis by formulating it as an image-to-image translation task using \acrfull{gan}, often using geometric or semantic cues to align the input and output domains \cite{projection_survey}. However, these approaches struggle to mitigate the hallucination properties inherent to generative networks and fail to demonstrate robust generalization to real-world scenarios. 

Other generative methods face even more critical limitations. NeRFs \cite{nerfs} and Gaussian splatting \cite{gaussian_splatting} overfit to individual scenes, require multiple non-overlapping input views, and demand heavy per-scene optimization, whereas diffusion models are computationally slow during inference. Consequently, GANs remain the most practical and flexible choice for end-to-end, real-world BEV image generation.

Despite these advances, only a few methods consider fusing information from multiple views \cite{bevgan,6imgto3d}. In particular, BevGAN \cite{bevgan} is among the first to tackle this challenge. It introduces a geometry-aware attention-based \acrshort{bev} projection module with adversarial learning, which encourages the network to respect the spatial layout of the scene and produce coherent pixel-wise \acrshort{bev} images. Nevertheless, it focuses primarily on generating visually plausible pixels rather than capturing the semantic structure of the environment. 

This work aims to address two fundamental questions: (i) whether incorporating semantic cues can improve generation quality and enhance semantic scene awareness, and (ii) whether this approach can generalize more effectively to real-world scenarios. 

To this end, we propose \acrfull{dgbevgan}, a multi-task generative framework that simultaneously synthesizes realistic \acrshort{bev} images and predicts \acrshort{bev} semantic masks from surround-view fisheye images (see Fig. \ref{fig:res_dgbevgan_intro}). As both tasks rely on accurate geometric alignment and spatial reasoning in \acrshort{bev} space, our approach extends BevGAN by introducing a novel generator that links the \acrshort{bev} latent representation between a \acrshort{bev} image generation head and a semantic segmentation head. This encourages the network to capture both photometric and semantic structure, leading to more informative and robust \acrshort{bev} features. 

We also investigate \acrfull{dtbevgan} a variant of BevGAN that adopts a two-stage training strategy to transfer knowledge from real to synthetic data (see Fig. \ref{fig:res_dtbevgan_intro}). The model is first trained on a real-world dataset to perform two specific tasks: semantic segmentation and detection of parking slots and vehicles center points in the \acrshort{bev} space. The learned weights are then used as an initialization to train the model on a synthetic dataset while freezing the encoder during the whole training.



\section{Related Work}

\subsection{\acrshort{bev} projection methods}

\acrshort{bev} projection methods aim to transform multi-view image features into a unified top-down representation. Existing approaches can be categorized into geometry-based and network-based methods \cite{projection_survey}. Geometry-based methods rely on explicit camera calibration to lift 2D image features into 3D space and then project them onto the ground plane, often using view deterministic transformation modules. This category further comprises depth-based BEV projection methods, such as LSS \cite{lss} and M2BEV \cite{m2bev} which estimate a latent depth distribution for image features before lifting them into 3D space and rasterizing the resulting frustums onto a BEV feature grid. 

Network-based methods implicitly incorporate
camera geometry using neural networks to learn a
cross-view mapping. In particular, attention-based approaches\cite{cvt,bartoccioni2022lara,yang2023bevformer,f2bev,irish,pham2024nvautonet} model multi-view integration through cross-attention mechanisms allowing more consistent \acrshort{bev} features aggregation compared to depth-based projection approaches. However, obtaining an improved \acrshort{bev} representation comes at the cost of increased computational complexity.

Recent advances in \acrshort{bev} image generation focus on leveraging richer 3D representations to improve fidelity and spatial coherence across views. One line of work explores TriPlane representations \cite{6imgto3d}, which encode 3D scenes across three orthogonal planes and enable efficient and detailed BEV synthesis. Another promising direction is the use of Gaussian splatting \cite{gaussian_splatting,gaussian_lss} to model the scene. GaussianBeV \cite{gaussianbev} generates BEV segmentation maps from different views by modeling scenes as collections of 3D Gaussians that can be projected into the BEV plane to generate more precise \acrshort{bev} segmentation maps. These methods highlight the shift from traditional 2D representations toward more expressive 3D-informed representations.

\subsection{Generative \acrshort{bev} Perception}


Early generative \acrshort{bev} perception methods relied on conditional GAN-based image-to-image translation frameworks \cite{cyclegan,pix2pix,pix2pixHD}. However, as they do not explicitly model the 3D geometry of the scene, they are highly sensitive to geometric discrepancies between views. 

Cross-view image-to-image translation models improve upon this by incorporating either geometric or semantic prior. Among geometry-based approaches, BridgeGAN \cite{bridgeGAN} synthesizes a BEV image from a single frontal image of a driving scene by progressively aligning features across frontal, homography and \acrshort{bev} views within a multi-GAN architecture. However, this approach strongly relies on the intermediate homography projection which leads to significant distortions in the generated BEV images. In the same category, a video-to-video translation model was designed to generate \acrshort{bev} driving sequences from egocentric RGB videos \cite{egocentric_video}. The model incorporates an additional branch for optical flow estimation to enforce temporal consistency across generated frames. However, it suffers from errors accumulation, leading to an increase in blur over time and global structural inconsistencies.

Semantic guidance can be incorporated in two ways. In \cite{xfork_seq,panogan}, the generator is forked to simultaneously generate \acrshort{bev} images and semantic maps and learn rich semantic features by optimizing alignment losses. Other works \cite{crossMLP,lggan,selectionGan,pi_trans} proposed to condition the generator on real target-view segmentation maps to learn shared representations that progressively align the source and target domains. Despite their effectiveness, semantic-guided approaches often rely on target-view segmentation during inference or employ large, complex architectures, which can limit their efficiency in learning accurate cross-view mappings.

In our proposed architecture, semantic and geometry cues are jointly incorporated through the semantic head and BEV projector that is explicitly designed to handle such view transformations. Furthermore, the semantic segmentation head can be discarded at inference time. 


\section{Proposed Method}

\subsection{Multi-task Learning Generative Network}
\begin{figure*}[!ht]
    \centering
    \includegraphics[width=1.0\linewidth]{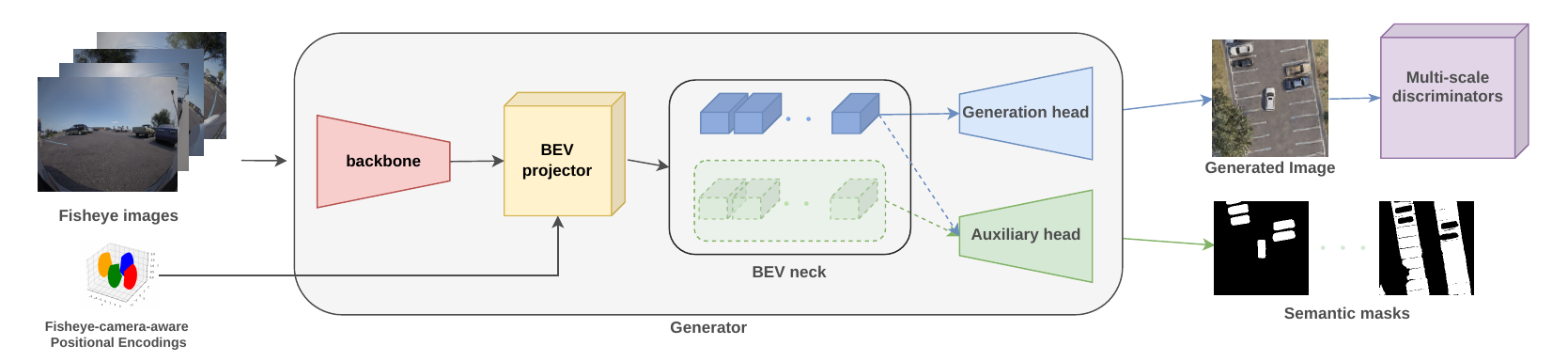}
  \caption{\acrshort{dgbevgan} framework. First, multi-scale Image features are extracted from surround-view fisheye images and combined with positional encodings derived from cameras extrinsics and intrinsics. These representations are mapped via a BEV projector into a geometry-aware BEV grid that is further refined by either a shared or separate task-specific BEV neck. Finally, dedicated decoders generate the semantic masks and BEV images. The generated BEV image and its ground truth image are processed by multi-scale discriminators for the discrimination process.}    \label{fig:mtl_archi}
\end{figure*}

Inspired by the BevGAN architecture \cite{bevgan}, we propose a multi-task generative network depicted in Fig.~\ref{fig:mtl_archi}. The underlying model adopts a geometry-guided cross-view image-to-image translation \acrshort{gan} architecture that takes as input a set of four surround-view fisheye images and their respective cameras calibration to generate a high-fidelity \acrshort{bev} image. Using attention mechanisms, the network implicitly learns the geometric relationships between views to generate more discriminative \acrshort{bev} feature representations.

The model processes the input fisheye images $(\mathbf{I_k} \in \mathbb{R}^{W \times H \times 3})_{k=1}^4$ through a backbone network to extract multi-scale feature maps. These features, together with camera-specific positional embeddings, are fed to a \acrshort{bev} projection module, which aggregates them into a unified \acrshort{bev} representation through cross-attention layers.

The resulting \acrshort{bev} features are refined via a BEV neck, then processed by two task-specific heads: a generation head that produces a \acrshort{bev} image and an auxiliary head that generates \acrshort{bev} semantic segmentation maps.

\subsubsection{\acrshort{bev} Projector}

Each input fisheye image $\mathbf{I_k}$ is passed to a feature extractor to produce multi-scale features $\phi_{k}$ at two different resolutions, each independently passed the \acrshort{bev} projector. The \acrshort{bev} projector is based on the dense query–based encoder introduced in cross-view transformers \cite{cvt} which is adapted to process images captured by four fisheye cameras. 
 
 The cross-attention layers are formulated such that queries correspond to \acrshort{bev} map embeddings, while key–value pairs are constructed from fisheye-camera-aware positional embeddings coupled with the extracted image features.


\subsubsection{BEV Neck}

The BEV neck serves to refine the common feature representations before it is forwarded to the task-specific heads. This module comprises 9 ResNet blocks, each consisting of two layers of reflection padding, a $3\times3$ convolution and instance normalization, separated by a ReLU activation, preserving spatial resolution via reflection padding and identity skip connections. Depending on the training strategy, the \acrshort{bev} neck can be either shared or duplicated for each task.

\subsubsection{Multi-task Heads}

Our model simultaneously performs two distinct tasks using a generation head and an auxiliary head. The generation head employs the transposed convolutional back-end described in \cite{bevgan} to reconstruct the \acrshort{bev} image from the shared feature representations.

The auxiliary head, built on the architecture from \cite{irish}, predicts class-specific binary semantic maps in the \acrshort{bev} space. These predictions are solely used during the optimization of the generator, as it provides additional supervision that encourages the generator to learn more discriminative and semantically meaningful feature representations, thereby benefiting both tasks.

\subsubsection{Multi-scale discriminators}
Multi-scale discriminators are used to improve the quality of the generated \acrshort{bev} images across different scales. Three identical convolutional PatchGAN classifiers $D_k, k = \{1,2,3\}$ are used. The input images are downsampled by a factor of $2^{k-1}$, allowing each discriminator to focus on features at a different spatial resolution: the first captures fine details, while the subsequent discriminators focus on coarser, large-scale structural patterns within the scene.

\subsection{Training Strategies}
The optimization scheme employed in BevGAN is such that the generator $G$ and discriminators $D_k, k = \{1,2,3\}$ are alternately optimized according to this objective: 
\begin{equation}
\begin{aligned}
L_{BevGAN} &=\sum_{k=1}^{3} L_{lsgan}(G,D_k)\\ & + \lambda_{IMG} \left ( \sum_{k=1}^{3} L_{FM}(G,D_k)
+ L_{VGG}(G)\right) 
\end{aligned}
\label{equa:global_loss}
\end{equation}
where $L_{lsgan}$ is least-square adversarial, $L_{FM}$ is the feature matching loss and $L_{VGG}$ is the VGG perceptual loss. 
$\lambda_{IMG}$ is the weight that balances the losses of the generation head.

\subsubsection{\acrfull{dgbevgan}}

\acrshort{dgbevgan} extends \eqref{equa:global_loss} to the multi-task learning setting by including an additional binary cross-entropy loss $L_{BCE}$ for the auxiliary head. 
\begin{equation}
\begin{aligned}
L_{DG_{BevGAN}} =   L_{BevGAN} + \lambda_{AUX} L_{BCE}
\end{aligned}
\label{equa:global_loss_dg}
\end{equation}
where $\lambda_{AUX}$ is a regularization weight for the auxiliary head. 

\subsubsection{\acrfull{dtbevgan}}

Direct training or fine-tuning on real-world datasets is not feasible, as neither our internal dataset nor publicly available datasets provide paired real-world surround-view fisheye images with corresponding \acrshort{bev} images. To address this limitation, we investigate an additional training strategy to reduce the domain gap between real and synthetic data. Specifically, \acrshort{dtbevgan} follows the same architecture as BevGAN but adopts a two-stage training strategy to transfer knowledge from real to synthetic data. First stage: the weights of the backbone and BEV projector are obtained from a first training a on real-world \acrshort{bev} dataset on two tasks: semantic segmentation and detection of parking slots and vehicles center points following the implementation in \cite{irish}. For the second stage: we train the generative task of our model using the optimization scheme in \eqref{equa:global_loss} on the synthetic dataset by freezing the backbone and BEV projector which are initialized with previously learned weights. This allows the generative head to exclusively leverage the representations learned from real-world data.




\section{Experiments}


\subsection{Parallel Domain Dataset}

The Parallel Domain dataset is a procedurally generated dataset that provides photo-realistic renderings from four surround-view cameras, along with a \acrshort{bev} camera that observes the scene from an orthogonal top-down perspective. In this work, data splits introduced in \cite{bevgan} are used, comprising 36,565 samples across three scenarios: highway driving, urban environments with high pedestrian density, and parking scenarios with varying parking slots.

Each scene is provided with additional annotations including calibration information for the four fisheye cameras and dense semantic segmentation annotations. The latter are used to train the auxiliary head. Although the original semantic masks comprise 68 classes, it is remapped to five task-relevant categories : car, parking spot, curbs, lane markings and road (highway). The remaining labels are aggregated into a single \textit{void} class.





\subsection{Evaluation Metrics}
In order to quantitatively evaluate the quality of the generated images on sythetic dataset, several evaluation metrics are adopted :

\begin{itemize}
\item \textbf{\gls{psnr}} operates at the pixel level, measuring the ratio between the maximum signal value of an image and the power of the noise that corrupts it.
\item \textbf{\gls{msssim}} ranges from 0 to 1. It evaluates similarity between images across multiple scales by comparing luminance, contrast, and structural information.
\item \textbf{\gls{sd}} quantifies image sharpness by computing the difference between the gradients of real and generated images.
\item \textbf{\gls{lpips}} calculates perceptual differences between real and generated images by comparing feature map patches extracted from various layers of a pre-trained network (e.g., VGG, AlexNet, or SqueezeNet) using L1 distance.
\item \textbf{\gls{fid}} employs the Frechet distance to assess differences between the distributions of real and generated images at deep layers of an Inception-v3 classifier.
\end{itemize}

\subsection{Implementation Details}

In all experiments, the feature extractor used is \textit{EfficientNet-V2 Medium} \cite{efficientnet}. The optimization weights $\lambda_{IMG}$ and $\lambda_{AUX}$ are respectively set to 1 and 10. Other networks and optimization parameters follow the ones in \cite{bevgan}.

All models are trained on a \textit{40G NVIDIA A100 GPU} for $80$ epochs on Parallel Domain Dataset. We use AdamW optimizer and the one-cycle learning rate scheduler with a learning rate of $2 \times 10^{-4}$ for both generator and discriminators. The batch size is set to 9 as it is the largest size that the model can accommodate within the GPU capacity.

Surround-view fisheye images are resized to $640 \times 528$ and \acrshort{bev} images are cropped and resized such that it covers an area of $\pm 12m$ around the ego-vehicle which corresponds to a pixels resolution of $200 \times 200$.

\subsection{Results}

BevGAN, the only state-of-the-art method for cross-view \acrshort{bev} image generation from surround-view fisheye images, exhibits limited generalization capability on real-world data. Consequently, our approaches are compared against its augmented variant, denoted as BevGAN$^\dagger$ in the original work \cite{bevgan}, which demonstrates improved generalization. For the sake of clarity and simplicity, we refer to this augmented version simply as BevGAN throughout the remainder of this paper.

\subsubsection{Quantitative comparison on Synthetic dataset}

\label{ablation_study}

A first study was conducted on Parallel Domain dataset to investigate the impact of the BEV neck design and the benefits of different data augmentation strategies on our multi-task learning framework.

Table \ref{ablation_gen} and Table \ref{ablation_seg} present a quantitative evaluation of \acrshort{dgbevgan} variants on the generative and predictive tasks, respectively. Two BEV neck configurations are explored: a shared configuration, where both task heads operate on a single common BEV neck and a task-separated configuration, where the same BEV neck architecture is duplicated such that each task head has its own independent BEV neck. Regarding data augmentation strategies, the following settings are considered:

\begin{itemize}
    \item Image-level data augmentations : image dropout with a probability $ p \in [0.0, 0.01]$, sharpening, change in brightness and hue channels and roll rotations of one degree per camera.

    \item \acrshort{bev} Flip Left/Right (BEV F-LR) on yaw axis with a probability of 0.5.
    
\end{itemize}

\begin{table*}[tb]
\caption{Architectural and methodical evaluation of DG-BevGAN variants for the BEV image generation task on Parallel Domain.} 
\begin{center}
\begin{tabular}{ccc|ccccc}
\hline
 Model&BEV neck&Augmentations&PSNR$(\uparrow)$&MS-SSIM$(\uparrow)$&LPIPS$(\downarrow)$&SD$(\downarrow)$&FID$(\downarrow)$\\
\hline
    Baseline &Shared&--&22.18&0.75&0.21&0.19&66.73\\  
    DG-BevGAN$^\ddagger$&Shared&IMG&22.04&0.75&0.22&0.19&66.80\\  
    DG-BevGAN$^\star$&Shared&IMG + BEV F-LR&22.50&0.76&0.18&0.21&67.24\\ 
    DG-BevGAN&Separate&IMG + BEV F-LR&\textbf{\textbf{22.60}}&\textbf{\textbf{0.78}}&\textbf{\textbf{0.18}}&\textbf{\textbf{0.18}}&\textbf{\textbf{59.34}}\\ 
    

\end{tabular}
\label{ablation_gen}
\end{center}
\end{table*}

\begin{table*}[tb]
\caption{Architectural and methodical evaluation of DG-BevGAN variants for semantic segmentation task on Parallel Domain.}
\begin{center}
\begin{tabular}{ccc|ccccc}
\hline
 \multirow{2}{*}{Method}&\multirow{2}{*}{\acrshort{bev} neck}&\multirow{2}{*}{Augmentations}& \multicolumn{5}{c}{IOU @80} \\ 
 \cline{4-8} &&&car&parking spot&curbs&lane marking&road\\
    \hline
 
 Baseline&Shared&--&0.73&0.69&0.26&0.40&0.91\\  
 DG-BevGAN$^\ddagger$&Shared&IMG&0.73&0.69&0.28&0.40&0.91\\  
 DG-BevGAN$^\star$&Shared&IMG + BEV F-LR&0.74&0.71&0.26&0.39&0.91\\ 
 
DG-BevGAN &Separate&IMG + BEV F-LR&\textbf{0.76}&\textbf{0.75}&\textbf{0.37}&\textbf{0.47}&\textbf{0.93}\\ \hline \hline 
Seg. task only &Separate& IMG + BEV F-LR& 0.75& 0.75& 0.34&0.40&0.92\\ 
\end{tabular}
\label{ablation_seg}
\end{center}
\end{table*}

Compared to the baseline model which uses a shared BEV neck without augmentations, DG-BevGAN$^\ddagger$ demonstrates that adding image augmentation maintains comparable performance on the semantic segmentation task, but leads to a degradation in the generative task on synthetic data. This behavior can be explained by the fact that image augmentations alter the visual appearance of the generated BEV images, which are primarily evaluated using perceptual and image-based metrics. Adding both IMG and BEV F-LR augmentations further lead to better performance than the baseline, increasing PSNR to $22.5db$ and MS-SSIM to $0.76$.
Overall, \acrshort{dgbevgan} achieves superior results, outperforming single-task semantic segmentation across all evaluation metrics. These results indicate that the multi-task framework benefits each individual task and using a BEV neck for each task significantly improves perceptual quality and structural consistency, highlighting the benefit of task-specific feature specialization within the multi-task framework.

Table \ref{tab_pdd} reports the quantitative evaluation of \acrshort{dgbevgan} against BevGAN and \acrshort{dtbevgan} on the synthetic dataset. Overall, the results show that \acrshort{dgbevgan} provides the best trade-off between reconstruction fidelity, perceptual quality and realism.
\begin{table}[b]
\caption{Quantitative evaluation of DG-BevGAN and state-of-the-art methods for generative task on Parallel Domain Dataset.}
\begin{center}
\setlength{\tabcolsep}{4pt}
\begin{tabular}{cccccc}
\hline
 Model&PSNR$(\uparrow)$&MS-SSIM$(\uparrow)$&LPIPS$(\downarrow)$&SD$(\downarrow)$&FID$(\downarrow)$\\
\hline
    BevGAN&\textbf{22.7}&0.76&0.23&0.2&70\\\hline\hline
    DG-BevGAN&22.6&\textbf{0.78}&\textbf{0.18}&\textbf{0.18}&\textbf{59.34}\\ 
    \hline\hline
    DT-BevGAN&17.63&0.56&0.32&0.22 &80.84\\
\end{tabular}
\label{tab_pdd}
\end{center}
\end{table}
Although DG-BevGAN exhibits a marginally lower PSNR compared to BevGAN, it consistently outperforms all competing methods on other metrics. This indicates that the segmentation-guided supervision promotes structural coherence and perceptual realism rather than optimizing strict pixel-wise reconstruction fidelity. Consequently, the model introduces minor pixel-level deviations to which PSNR is particularly sensitive, leading to a slight decrease in this metric despite improved perceptual quality. The substantial reductions in LPIPS ($+21\%$) and FID ($+15\%$) compared to BevGAN show that DG-BevGAN produces perceptually more realistic images while better preserving semantic structure of the scenes.

In contrast, DT-BevGAN, despite the superior structural fidelity shown in inferred BEV images (see Section \ref{Results:Qualitative}), exhibits a notable drop in performance compared to BevGAN, suggesting that features learned during the initial pre-training do not effectively transfer perceptual information to the generative task. This can be attributed to two main factors: the task and domain differ between the training stages and features learned from the first training stage preserve geometric structure as reflected by the consistent SD value but lack critical perceptual cues such as texture and color, which are essential for high-quality generation.

\subsubsection{Qualitative comparison on Parallel Domain Dataset} \label{Results:Qualitative}

\begin{figure*}[!htb]
\centering
\belowcaptionskip1ex
\subfloat[Ground truth.\label{fig:res_gt_pdd}]{
 \parbox{0.3\linewidth}{
    \includegraphics[width=\linewidth]{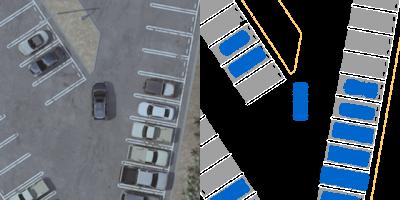}
    \includegraphics[width=\linewidth]{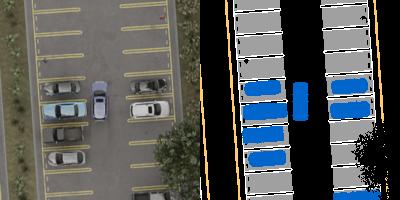}}}
\subfloat[BevGAN.\label{fig:res_bevgan_dagger_pdd}]{
\parbox{0.15\linewidth}{
    \includegraphics[width=\linewidth]{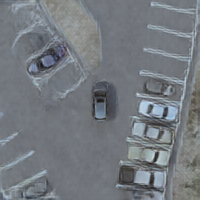}
    \includegraphics[width=\linewidth]{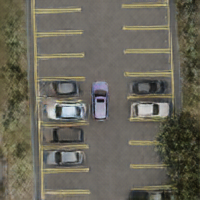}}}
\subfloat[DT-BevGAN.\label{fig:res_dtbevgant_pdd}]{
\parbox{0.15\linewidth}{
    \includegraphics[width=\linewidth]{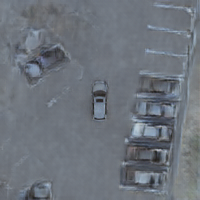}
    \includegraphics[width=\linewidth]{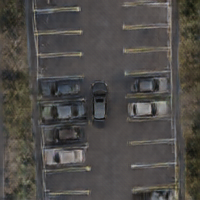}
    }}
\subfloat[DG-BevGAN.\label{fig:res_dgbevgant_pdd}]{
\parbox{0.3\linewidth}{
    \includegraphics[width=\linewidth]{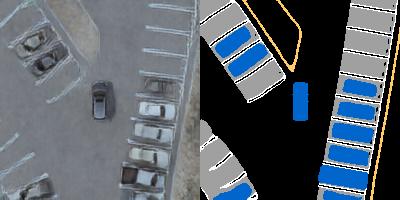}
    \includegraphics[width=\linewidth]{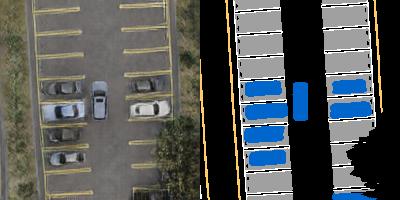}}}
\caption{Qualitative comparison between DG-BevGAN and state-of-the-art methods on Parallel Domain dataset.
}
\label{fig:res_pdd}
\end{figure*}

Fig. \ref{fig:res_pdd} presents the qualitative results obtained with all variants of BevGAN on the BEV image generation task. Overall, all the present methods capture the global scene layout and the vehicles placements. Among them, \acrshort{dgbevgan} produces the most realistic \acrshort{bev} images closely matching the corresponding ground truth images. It better preserves fine-grained details such as parking slot markings, vehicle contours and overall scene contrast, while maintaining structural fidelity thanks to guidance of semantic layouts. In comparison, \acrshort{dtbevgan} still exhibits noticeable artifacts in object generation and struggles to consistently reproduce accurate colors and textures. BevGAN also has difficulty to reliably maintain the correct scene layout.

\subsubsection{Qualitative comparison on real-world data}

\begin{figure*}[!htb]
\centering
\belowcaptionskip1ex

\subfloat[Fisheye images.]{
\includegraphics[width=0.257\linewidth]{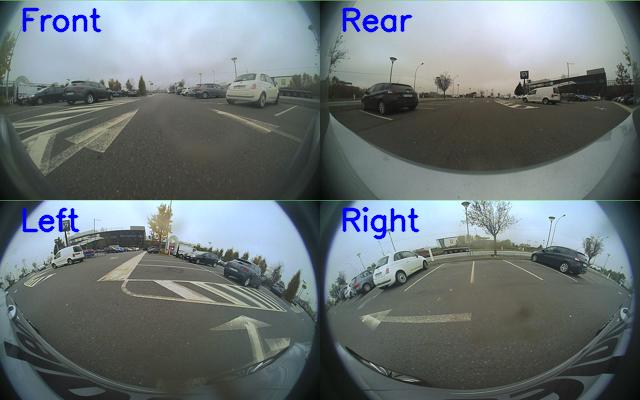}}%
\subfloat[BevGAN.]{
\includegraphics[width=0.16\linewidth]{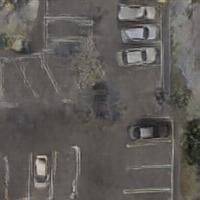}}%
\subfloat[DT-BevGAN.]{
\includegraphics[width=0.16\linewidth]{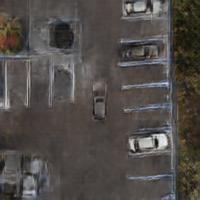}}%
\subfloat[DG-BevGAN.\label{fig:res_belleEpine_tournant}]{
\includegraphics[width=0.32\linewidth]{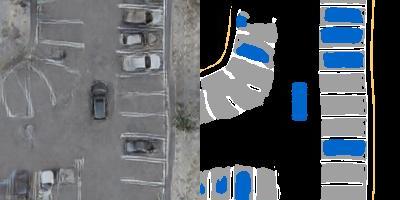}}

\subfloat[Fisheye images.]{
\includegraphics[width=0.257\linewidth]{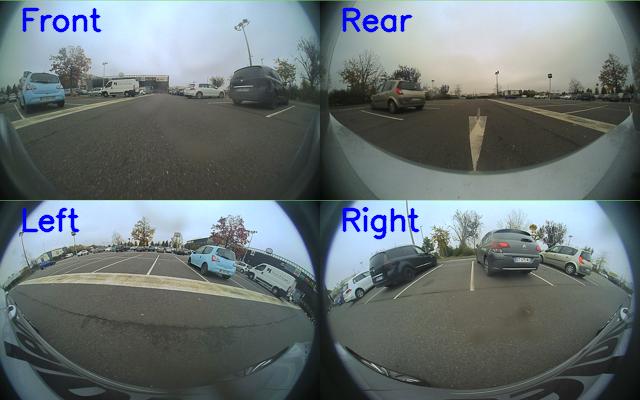}}%
\subfloat[BevGAN.]{
\includegraphics[width=0.16\linewidth]{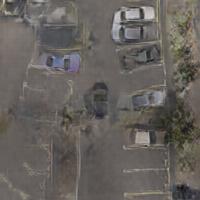}}%
\subfloat[DT-BevGAN.\label{fig:res_dt_bevgan}]{
\includegraphics[width=0.16\linewidth]{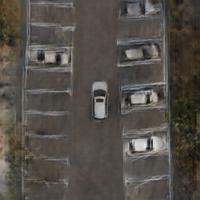}}%
\subfloat[DG-BevGAN.]{
\includegraphics[width=0.32\linewidth]{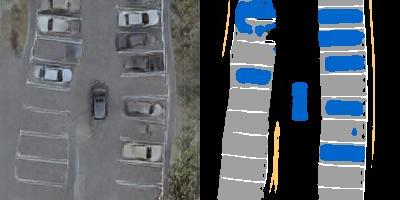}}

\subfloat[Fisheye images.]{
\includegraphics[width=0.257\linewidth]{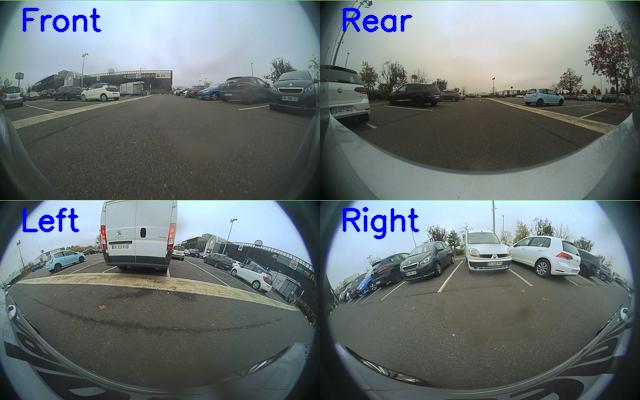}}%
\subfloat[BevGAN.]{
\includegraphics[width=0.16\linewidth]{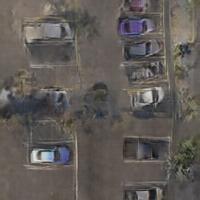}}%
\subfloat[DT-BevGAN.]{
\includegraphics[width=0.16\linewidth]{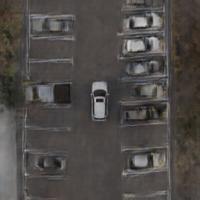}}%
\subfloat[DG-BevGAN.]{
\includegraphics[width=0.32\linewidth]{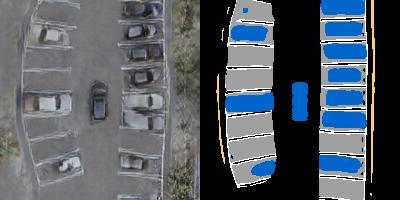}}

\subfloat[Fisheye images.]{
\includegraphics[width=0.257\linewidth]{images/results/belleEpine/belleEpine_fisheye_combined_713.jpg}}%
\subfloat[BevGAN.]{
\includegraphics[width=0.16\linewidth]{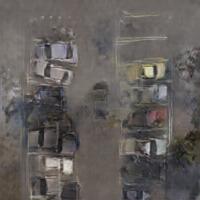}}%
\subfloat[DT-BevGAN.]{
\includegraphics[width=0.16\linewidth]{images/results/belleEpine/RecFile_1_20211115_140525_ethcammjpeg_1_1_oImageBEV_713_dtbevgan.jpg}}%
\subfloat[DG-BevGAN.\label{tree_exemple}]{
\includegraphics[width=0.32\linewidth]{images/results/belleEpine/belleEpine_gen_combined_713.jpg}}

\subfloat[Fisheye images.]{
\includegraphics[width=0.257\linewidth]{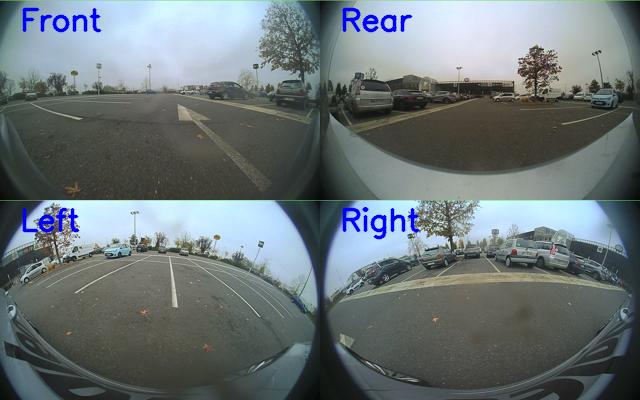}}%
\subfloat[BevGAN.]{
\includegraphics[width=0.16\linewidth]{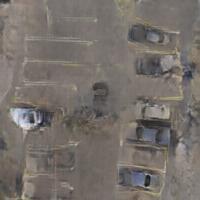}}%
\subfloat[DT-BevGAN.]{
\includegraphics[width=0.16\linewidth]{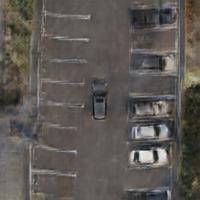}}%
\subfloat[DG-BevGAN.]{
\includegraphics[width=0.32\linewidth]{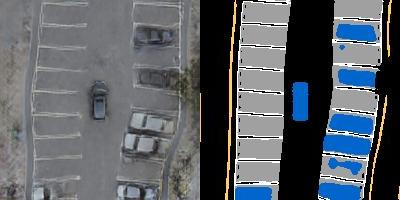}}

\caption{Qualitative comparison between DG-BevGAN and state-of-the-art methods on BEV real-world dataset. 
}
\label{fig:res_belleEpine}

\end{figure*}

The aim of our study is to obtain a model that effectively generalizes to real-world data for practical applications. To evaluate this, our model is tested on an a real-world sequence acquired from fisheye-cameras mounted on a vehicle, as shown in Fig. \ref{fig:res_belleEpine}. While BevGAN effectively captures the overall layout of the scenes, including parking slot locations and vehicle positions, it still struggles to accurately generate objects in the scene. The model produces noticeable artifacts and has difficulty reproducing fine details and perceptual cues, such as precise shapes and colors of vehicles and parking lots.

In comparison, both \acrshort{dtbevgan} and \acrshort{dgbevgan} demonstrate enhanced perceptual quality and structural consistency, with well-defined parking spots and accurate vehicles placement for both occupied and empty parking spots. Specifically, \acrshort{dtbevgan} shows a stronger understanding of geometric layout of the scene, thus show high structural fidelity by effectively generating perpendicular parking slots (see in Fig. \ref{fig:res_belleEpine_tournant}), but it still struggles to capture more detailed textures and accurate colors including scene brightness and vehicle colors. In contrast, \acrshort{dgbevgan} offers a balance between structural accuracy and perceptual quality. Guided by semantic layout, it consistently captures the geometry and semantics of the scene: perpendicular parking slots in Fig. \ref{fig:res_belleEpine_tournant} are present but distorted such that a turning trajectory around the curb on the left side of the vehicle is created. Furthermore, vehicle textures and colors are more faithfully rendered and the overall brightness of the image aligns closely with the input. However objects like low ground vegetation are confused with trees (see Fig.\ref{tree_exemple}). Nevertheless, this represents an improvement over \acrshort{dtbevgan} where such objects are completely ignored since they were not considered in segmentation task during the first training phase.

Overall, these observations align with the quantitative metrics, confirming that DG-BevGAN provides the best balance of structural fidelity and perceptual realism.

\begin{figure*}[!htb]
    \centering
    \belowcaptionskip1ex
    \subfloat[Fisheye images.]{
        \includegraphics[width=0.257\linewidth]{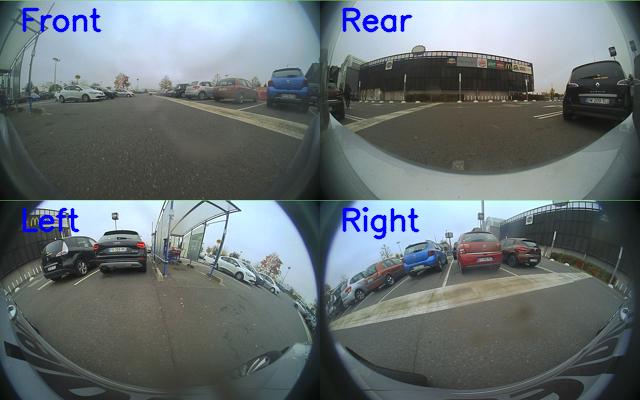}\label{shopping_exemple}}
    \subfloat[BevGAN.]{
        \includegraphics[width=0.16\linewidth]{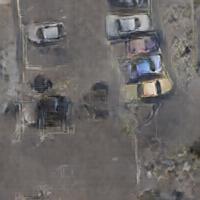}}
    \subfloat[\acrshort{dtbevgan}.]{
        \includegraphics[width=0.16\linewidth]{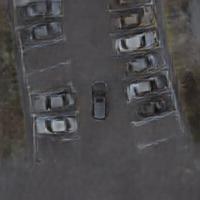}}
    \subfloat[DG-BevGAN.]{
        \includegraphics[width=0.32\linewidth]{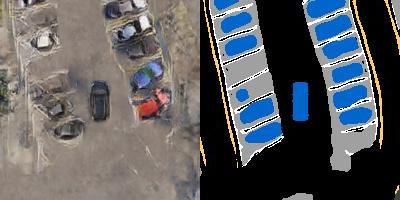}}

    \subfloat[Fisheye images.]{
        \includegraphics[width=0.257\linewidth]{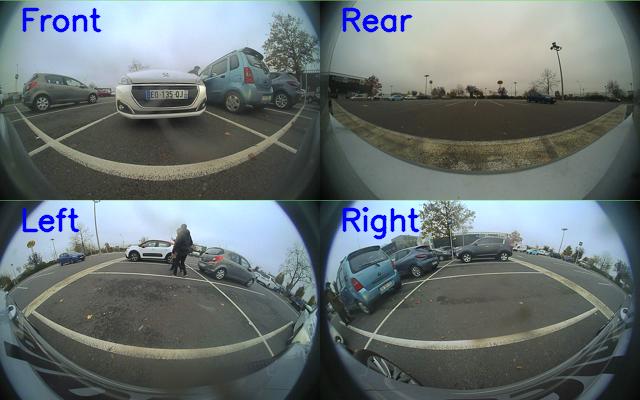}}
    \subfloat[BevGAN.]{
        \includegraphics[width=0.16\linewidth]{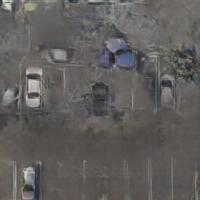}}
    \subfloat[\acrshort{dtbevgan}.]{
        \includegraphics[width=0.16\linewidth]{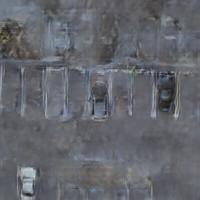}\label{double_parking}}
    \subfloat[DG-BevGAN.]{
        \includegraphics[width=0.32\linewidth]{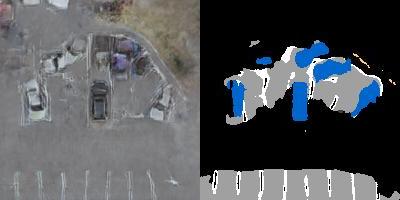}\label{fig:res_dgbevgan_bad_exemples}}

    \caption{Exemples of generation \textbf{failure case} on real-world dataset. }
    \label{fig:res_belleEpine_bad_exemples}
\end{figure*}

Another observation is that all models are highly dependent on the synthetic dataset, from which they acquire their perceptual knowledge, and thus struggle to generalize to real-world data distributions. Although \acrshort{dgbevgan} performs well in most scenarios, certain challenging cases highlight its limitations, as illustrated in Fig. \ref{fig:res_belleEpine_bad_exemples}. In real-world environments, where the model encounters complex objects it has not seen during training, it often fails to generate coherent representations. For instance, fisheye images in Fig. \ref{shopping_exemple} contain buildings and shopping cart corrals that are incorrectly interpreted as distorted vehicles, reflecting the model bias toward shapes it has mostly learned. Similarly, in Fig. \ref{double_parking}, the model struggles to accurately capture the scene layout due to the presence of a double-sided parking arrangement, which it has never encountered before.

\section{Conclusion}

In this work, we present two approaches, \acrshort{dgbevgan} and \acrshort{dtbevgan}, built upon the geometry-guided generative model, BevGAN, to improve the generalization of BEV image synthesis in real-world scenarios. \acrshort{dgbevgan} is a multi-task generative framework that jointly trains a generative head along an auxiliary semantic segmentation head to produce a realistic BEV image and its corresponding semantic map from four surround-view fisheye cameras. 

In contrast, \acrshort{dtbevgan} adopts a two-stage training strategy to transfer knowledge from real to synthetic data. The model is first trained on the real \acrshort{bev} dataset only on the semantic segmentation head. The learned weights are then used as initialization to train the generative head on the synthetic Parallel Domain dataset.

 By leveraging a multi-task learning representation, our approach encourages the network to capture both geometric structure and semantic information. It is particularly observed in qualitative evaluations on real-world, which show an improved structural consistency, semantic fidelity, and visual coherence compared to BevGAN. Quantitative results further demonstrate that \acrshort{dgbevgan} outperforms both \acrshort{dtbevgan} and BevGAN across all evaluation metrics. Full inference on a real vehicle with previously unseen camera configurations assesses of the feasibility and practical value of deploying GAN-based BEV synthesis models in real driving scenarios, paving the way for more robust and interpretable visualizations in autonomous driving and driver-assistance systems.

Future work will investigate novel scene representations, such as Tri-Perspective View (TPV) \cite{tpv,6imgto3d} and Gaussian-based representations \cite{gaussian_splatting,gaussianbev}, to provide a more robust and expressive encoding of 3D space. We also aim to develop task-driven evaluation metrics that better quantify uncertainties in generated BEV images, considering factors such as object presence or absence (e.g., the number of correctly generated vehicles), regions visibility and the overall scene coverage. Future works include the collection of a real-world dataset of paired fisheye images and corresponding BEV images for benchmarking.

\end{document}